\documentclass[10pt,a4paper,twocolumn]{article}
\usepackage{cmap}
\usepackage[T1]{fontenc}
\usepackage{lmodern}
\usepackage{amsmath,amssymb}
\usepackage{accsupp}
\usepackage[a4paper,margin=19mm,columnsep=6mm]{geometry}
\usepackage{graphicx,booktabs,tabularx,float,balance}
\usepackage[font=small,labelfont=bf,labelsep=period]{caption}
\usepackage{microtype}
\usepackage[hidelinks]{hyperref}
\input{glyphtounicode}
\pdfglyphtounicode{negationslash}{0021}
\makeatletter
\let\cmap@set@OMS\empty
\makeatother
\hypersetup{pdftitle={Exact Request Reuse for Regression Testing in Retrieval-Augmented Generation},
  pdfauthor={Umesh Tharuka Malaviarachchi}}
\title{Exact Request Reuse for Regression Testing in Retrieval-Augmented Generation}
\author{Umesh Tharuka Malaviarachchi\\Xylos Labs}
\date{}

\newcommand{\RegressionEquation}{%
  \hbox{\BeginAccSupp{method=escape,
    ActualText={Regression = 1[p0 = y0] * 1[p1 != y1]}}%
    \(\displaystyle\text{Regression} = \mathbf{1}[p_0 = y_0]
    \cdot \mathbf{1}[p_1 \not= y_1]\)\EndAccSupp{}}%
}

\begin{document}
\maketitle

\nocite{ref01,ref02,ref03,ref04,ref05,ref06,ref07,ref08,ref09,ref10,ref11,ref12,ref13}

\begin{abstract}

A document update can make a previously correct answer obsolete even when a retrieval-augmented generation (RAG) system sends the generator exactly the same request. We evaluate a retesting procedure that rebuilds the post-update request, reuses the previous output when the full request matches, and scores every output against its current reference. For a deterministic decoder, this procedure reproduces the outputs and regression decisions of a full rerun. A replay of six Go, pandas, and CPython release transitions saved 81 of 172 post-update generations (47.1\%) and recovered all 11 archived regressions. A fresh, uncached evaluation on 64 HoH questions and two generators found 12 exact matches among 128 four-passage requests (9.4\%). Reuse preserved all 29 observed regressions. Reducing the HoH context to one passage raised eligibility to 66 of 128 requests. The change lowered Qwen accuracy by 7.81 percentage points and raised SmolLM2 accuracy by 25.00 points. Exact reuse can therefore reduce the generation cost of a full retest, with savings that depend on the workload and the retrieval configuration.

\end{abstract}

\section{Introduction}\label{sec:1}

When pandas removed \texttt{DataFrame.applymap} in version 3.0 \cite{ref01}, the correct answer to a question about whether the method was available changed. In our retest, the retrieved passages and the rest of the generator request remained identical across the pandas 2.2 and 3.0 snapshots. The model's previous answer was still the one we expected it to produce. The answer had nevertheless become wrong for the new release. We could detect that regression by applying the updated reference to the archived output.

This example exposes two decisions that are easy to conflate in a RAG quality gate. The first is whether a document update requires another call to the generator. The second is whether the previous answer still meets the current evaluation criterion. Retrieval-augmented generation \cite{ref02} makes the first decision depend on the evidence that actually enters the request. Versioned evaluation makes the second decision depend on the reference for the current snapshot. Corpus changes can affect either quantity independently.

We rebuild the generator request for each question against the updated corpus and reuse its archived answer on an exact match. A changed request or a missing archive entry triggers a new generation. Every answer is scored against the current reference. The study asks three questions. How much generation can exact reuse remove while preserving regression decisions? How much does rescoring matched requests help when calls are capped? How does context depth change reuse, answer quality, and token cost? We answer these questions on versioned software documentation and temporal Wikipedia questions.

\section{Related work}\label{sec:2}

VersionRAG models document lineage and routes queries to the relevant release \cite{ref03}. Its VersionQA-Software corpus supplies the documentation snapshots used here. HoH measures how outdated evidence affects retrieval and generation on temporally annotated Wikipedia questions \cite{ref04}. We use those observations to build two controlled update windows and compare the generations before and after each update. The outcome of interest in this study is the amount of generation needed to re-evaluate a fixed question bank.

Prior work has considered how RAG systems should be tested when their corpora change. Kim, Pasini, and Tonella perturb the index and retrieved context to test expected relationships between outputs \cite{ref05}. Morita, Sanderson, and Hewitt align policy provisions across releases to track which gold answers can still be compared \cite{ref06}. Their longitudinal evaluation highlights why a test suite needs current references. Our experiments use the reference for each snapshot to distinguish a reference change from a correct-to-incorrect prediction transition.

Output caching is already available in evaluation software. The EleutherAI evaluation harness, for example, supports storing model responses in a local database \cite{ref07}. Prompt Cache reuses attention states for shared prompt segments during inference \cite{ref08}. The contribution here is a versioned retest protocol that makes the conditions for output reuse explicit, then measures the savings and verifies what happens to regression decisions when reference answers are updated.

\section{Retest protocol}\label{sec:3}

\subsection{Requests, predictions and references}\label{sec:3.1}

Let $x_0$ and $x_1$ be the complete requests for a question under the old and new corpus snapshots. Let $y_0$ and $y_1$ be the reference answers for those snapshots. A fixed generator $G$ produces $p_0$ = $G$($x_0$) and $p_1$ = $G$($x_1$). We define a regression as a correct-before, incorrect-after outcome. The indicator 1[\ensuremath{\cdot}] equals one when its condition holds.

\[
\RegressionEquation
\]

A change in the reference occurs whenever $y_0$ and $y_1$ differ. The predictions can remain correct across a reference change when the model updates its answer. They can also regress under a stable reference when the evidence entering the request changes. For accuracy, we divide correct predictions by all scored cases. For a regression rate, we divide regressions by the number of cases the model answered correctly before the update.

\subsection{Why exact reuse preserves scores}\label{sec:3.2}

Assume that the complete request specifies every input the decoder uses, the decoder returns the same output when that request is repeated, and the archived output is available. On a request match, $x_1$ = $x_0$ implies $G$($x_1$) = $G$($x_0$), so the archived output equals the output of a fresh call. On a miss, the procedure calls $G$($x_1$) directly. Both paths produce the same post-update prediction as full rerunning. Applying the same current reference and scoring rule therefore gives the same regression decision in each case. The argument also holds when the reference changes.

\subsection{Implementation and a fixed generation budget}\label{sec:3.3}

The key is a SHA-256 digest of a canonical serialization of the ordered messages and generator settings. These settings include the checkpoint digest, backend version, CPU configuration, chat format, output grammar, and decoding parameters. The question, ordered answer choices, and retrieved passages are serialized as part of the messages. The reference is stored separately for scoring. An operational implementation must also capture any other inputs that affect generation, including visible dates, tool results, or hidden context. Fresh repeats provide an empirical check on the determinism assumption for a particular backend.

Of $N$ after-update requests with an archived prediction, $H$ exact matches reduce the number of new generations to $N$ \ensuremath{-} $H$ while retaining $N$ scored outcomes. When the budget falls below that requirement, the procedure first scores the exact matches and spends the remaining generation budget on selected changed requests. We compare uniform selection, the impact of removed historical retrievals, similarity to edited passages, and a combined score based on historical impact and likely new retrievals. Those selectors use retrieval and corpus information before access to current answers or correctness labels. Ties at a cutoff are evaluated as uniform expectations.

\section{Experimental design}\label{sec:4}

\subsection{Versioned software documentation}\label{sec:4.1}

The software study uses documentation from a pinned release of VersionQA-Software \cite{ref03}. The pilot covers Go 1.22 to 1.23, Go 1.23 to 1.24, and pandas 2.2 to 3.0. It contains 29 questions, of which 17 recur across the two Go transitions. This yields 46 question-transition pairs, evaluated with Qwen. A held-out CPython replication follows versions 3.11 through 3.14. Its 21 questions recur across three transitions, yielding 63 question-transition pairs. Both generators answer the CPython questions. Together, the pilot and replication yield 172 model-question-transition pairs. References were drawn from the documentation for each release and checked against version-specific evidence anchors.

\subsection{Temporal questions from HoH}\label{sec:4.2}

The frozen HoH-QAs sample contains 64 distinct pages \cite{ref04}. Each of two windows, July to August and October to November 2024, contributes 16 cases with a documented answer change and 16 carried-forward cases with no documented change within that window. Each snapshot has a search pool of 1,600 benchmark evidence excerpts available by its date. We use the same question, answer choices, and option order before and after the update. The two generators each answer all 64 questions, yielding 128 model-question-transition pairs per evaluated context depth.

\begin{table}[tbp]
\centering
\small
\setlength{\tabcolsep}{2pt}
\begin{tabularx}{\columnwidth}{@{}>{\raggedright\arraybackslash}X>{\centering\arraybackslash}X>{\centering\arraybackslash}X>{\centering\arraybackslash}X@{}}
\toprule
\textbf{Evaluation panel} & \textbf{Question transitions} & \textbf{Checkpoints} & \textbf{Pairs per depth}\\
\midrule
Go and pandas & 46 & 1 & 46\\
CPython & 63 & 2 & 126\\
HoH-QAs & 64 & 2 & 128\\
\bottomrule
\end{tabularx}
\caption{Evaluation units. A model--question transition is one question evaluated by one checkpoint before and after a document update. The same HoH questions were used at both evaluated depths.}\label{tab:1}
\end{table}

\subsection{Retrieval, decoding and validation}\label{sec:4.3}

The retriever combines word and character n-gram hashing vectors and ranks passages by cosine similarity with stable tie handling. The primary setting supplies four ordered passages. A paired HoH experiment keeps only the first passage and holds the other request settings fixed. An additional retrieval-only sweep measures prompt identity and retrieval of the benchmark evidence row at one, two, and four passages.

We run Qwen2.5-0.5B-Instruct \cite{ref09} and SmolLM2-1.7B-Instruct \cite{ref10} on CPU using local Q4\_K\_M checkpoints. Decoding uses temperature zero and a grammar that admits one of two displayed choices. The software archives used in-process memoization. We therefore check trace replay against the archive and rerun both sides of 18 selected matching pairs, covering 16 distinct fingerprints, with the generation state reset. In HoH, the four-passage evaluation generates both snapshots independently for every pair. The one-passage evaluation reuses exact outputs and issues 16 additional fresh repeats across the two models to audit those hits.

The context comparison pairs the two depths by question and checkpoint. For uncertainty, we resample question transitions within the four strata defined by update window and reference-change status. We keep both model outcomes together on each resampled question, holding the two checkpoints fixed. We report descriptive percentile intervals from 10,000 bootstrap replicates.

\section{Results}\label{sec:5}

\subsection{Full-coverage regression testing}\label{sec:5.1}

\begin{figure}[tbp]
\centering
\includegraphics[width=\columnwidth]{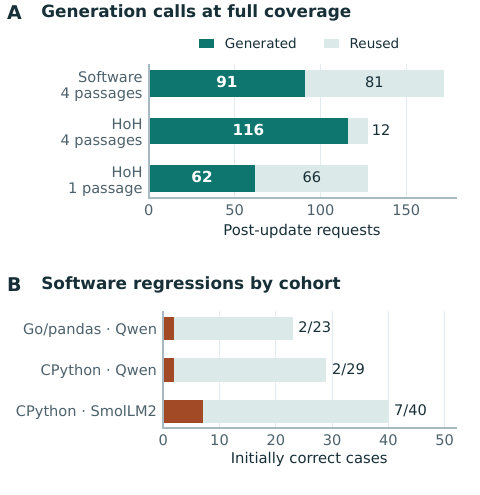}
\caption{Exact reuse at full scoring coverage. A, new and reused post-update outputs. B, regressions (orange) over initially correct predictions in each software cohort. Audit-only calls are excluded.}\label{fig:1}
\end{figure}

In the software replay, 81 of 172 after-update requests matched their archived counterparts. The procedure scored all 172 cases with 91 new generations and reproduced all 11 archived regressions (Figure~\ref{fig:1}A--B). All 18 independently regenerated probe pairs agreed with the archived predictions. On HoH, 12 of 128 four-passage requests matched. The uncached runs on both snapshots established that reusing those 12 outputs changed no predictions or regression decisions. All 29 observed regressions remained detectable, nine on Qwen and 20 on SmolLM2.

Four software matches had a changed reference. The pandas \texttt{DataFrame.applymap} case was the only software regression among them. Skipping score updates on every exact match would have detected 10 of the 11 software regressions. The fresh repeat for the pandas case returned the archived answer, so the failure depended on rescoring with the new reference. Figure~\ref{fig:S1} shows cohort accuracy and release-level outcomes.

\subsection{Regression detection under a call budget}\label{sec:5.2}

\begin{figure}[tbp]
\centering
\includegraphics[width=\columnwidth]{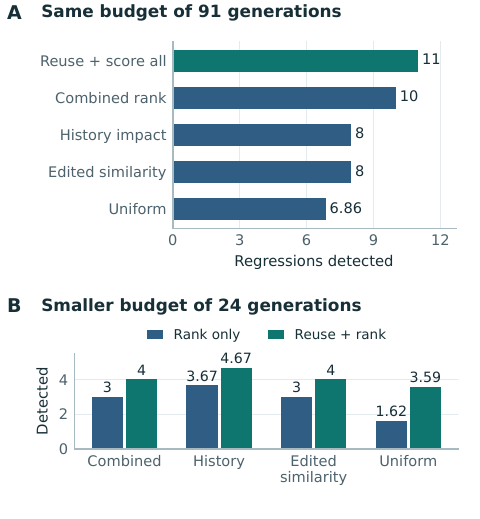}
\caption{Regression detection at fixed budgets. A, policy outcomes at the software panel's 91-call budget. B, selection alone and reuse followed by selection at 24 calls. Fractional counts are expectations under random selection or ties.}\label{fig:2}
\end{figure}

At the per-release budgets that sum to 91 new calls, exact reuse with full rescoring recovered all 11 software regressions. Ranking without reuse missed one with the combined selector, three with edited-passage similarity, and recovered an expected 6.86 with uniform selection (Figure~\ref{fig:2}A). With 24 calls, rescoring exact matches before allocating fresh generations with the combined rank detected four regressions, compared with three for that rank alone (Figure~\ref{fig:2}B). These results depend on the distribution of failures and are exploratory. Figure~\ref{fig:S2} includes a separate budget sweep for the CPython/SmolLM2 cohort.

\subsection{Retrieval depth and request identity}\label{sec:5.3}

\begin{figure}[tbp]
\centering
\includegraphics[width=\columnwidth]{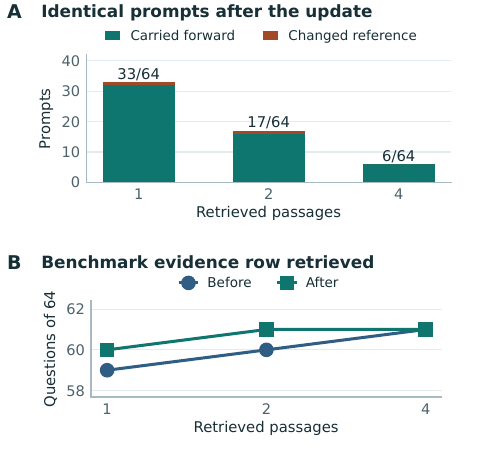}
\caption{Prompt identity and evidence availability. A, identical prompts among 64 HoH transitions. B, retrieval of the benchmark evidence row before and after the update. Depth two was evaluated for retrieval alone.}\label{fig:3}
\end{figure}

On the retrieval-only HoH sweep, 33, 17, and six of 64 prompts were identical at depths one, two, and four (Figure~\ref{fig:3}A). The benchmark evidence row was retrieved after the update on 60, 61, and 61 questions, respectively (Figure~\ref{fig:3}B). Matching the first passage was substantially more common than matching the entire four-passage prompt. Adding the snapshot date to the prompt made every before/after request distinct in this sample. Figure~\ref{fig:S3} shows the breakdown by window and reference status.

\subsection{Answer quality depends on the checkpoint}\label{sec:5.4}

\begin{figure}[tbp]
\centering
\includegraphics[width=\columnwidth]{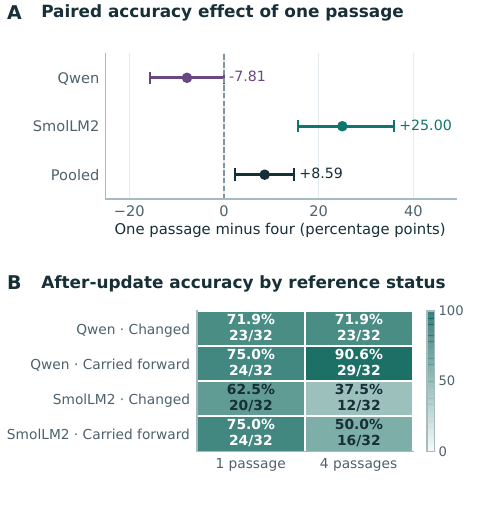}
\caption{Paired HoH accuracy at one and four passages. A, paired accuracy differences and descriptive 95\% stratified bootstrap intervals. B, after-update accuracy and correct counts by reference status, with 32 cases per cell.}\label{fig:4}
\end{figure}

Reducing the context from four passages to one lowered Qwen accuracy from 52/64 to 47/64 (\ensuremath{-}7.81 percentage points) and raised SmolLM2 accuracy from 28/64 to 44/64 (+25.00 points). The two checkpoints averaged +8.59 points (descriptive 95\% interval +2.34 to +14.84). The difference between their context effects was 32.81 points (interval +20.31 to +45.31). Figure~\ref{fig:4}A shows the paired estimates. In Figure~\ref{fig:4}B, Qwen scored 23/32 on changed references at either depth. Its advantage with four passages came from carried-forward cases. SmolLM2 scored higher with one passage in both strata.

One passage produced 21 regressions among 102 initially correct model--question pairs. Four passages produced 29 among 101. In the 92 pairs initially correct at both depths, 20 regressed at both depths, one only with one passage, and nine only with four (Figure~\ref{fig:S4}B). The one-passage run included 16 fresh repeats with no output disagreement at the sampled matches.

\subsection{Post-update generation cost}\label{sec:5.5}

\begin{figure}[tbp]
\centering
\includegraphics[width=\columnwidth]{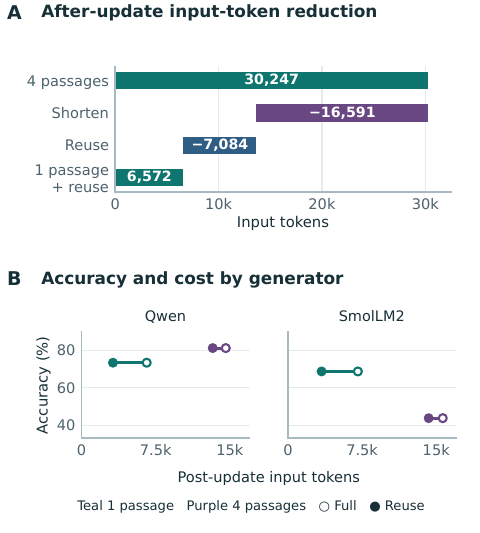}
\caption{Cost and quality after a document update. A, shortening context and reusing outputs reduce projected prompt tokens. B, observed accuracy is plotted at full and projected reuse cost. The estimates assume prior outputs are available.}\label{fig:5}
\end{figure}

With full generation, moving from four passages to one reduced input tokens from 30,247 to 13,656 (54.9\%). Reusing exact matches at depth one reduced the projected count to 6,572, a 78.3\% reduction against the four-passage full-generation baseline (Figure~\ref{fig:5}A). The validation issued 78 after-update calls including audit repeats. The projected reuse policy requires 62 calls with prior outputs available (Table~\ref{tab:2}). Figure~\ref{fig:5}B shows how the projected token savings move each configuration at its observed after-update accuracy.

\begin{table}[tbp]
\centering
\small
\setlength{\tabcolsep}{2pt}
\begin{tabularx}{\columnwidth}{@{}>{\raggedright\arraybackslash}X>{\centering\arraybackslash}X>{\centering\arraybackslash}X>{\centering\arraybackslash}X>{\centering\arraybackslash}X@{}}
\toprule
\textbf{HoH context} & \textbf{Full calls} & \textbf{Calls with reuse} & \textbf{Full input tokens} & \textbf{Input tokens with reuse}\\
\midrule
Four passages & 128 & 116 & 30,247 & 27,504\\
One passage & 128 & 62 & 13,656 & 6,572\\
\bottomrule
\end{tabularx}
\caption{After-update generation costs for 128 model--question pairs per depth. Reuse estimates exclude audit repeats and assume prior outputs are available. The estimates cover generation calls and input tokens.}\label{tab:2}
\end{table}

\section{Discussion and limitations}\label{sec:6}

The useful unit for deciding whether to regenerate is the model request. A document change can affect the index without altering the four passages sent to the model, and the same four passages can accompany a different reference. The gap between 47.1\% software reuse and 9.4\% HoH reuse shows how much the payoff can vary across evaluations. These panels differ in corpus composition, update windows, question construction, and the number of indexed passages. Those differences prevent attributing the reuse gap to a single factor.

Retrieval depth deserves a separate decision. One passage creates a shorter input and a larger set of possible matches in this experiment. Its quality effect also depends on the generator. Applying the reuse policy at the depth chosen for the application preserves the target configuration. Changing depth for the sake of reuse changes the evaluation itself and calls for a new quality comparison.

\subsection{Model scale and serving environment}\label{sec:6.1}

The request-reuse argument in Section~\ref{sec:3.2} depends on a repeatable decoder and a complete request key. It is independent of model size. The measured reuse, accuracy and cost results come from two small quantized CPU checkpoints. Transfer to 7B or 70B models, GPU backends, and commercial APIs remains untested. A hosted service may change its serving configuration behind a stable model name. An API deployment could record the available model snapshot and backend identifier, revalidate after changes, and regenerate when it cannot establish request equivalence. The call and token savings leave end-to-end latency and billing to be measured separately.

\subsection{Retrieval and chunking}\label{sec:6.2}

The experiments use lexical word and character n-gram features. A dense or hybrid retriever can change the retrieved passages and their order. Changes to the chunking, reranking or prompt packing can also change the exact request. Even the same set of passage identifiers can yield a different serialized prompt. The direction and size of the effect on reuse are empirical questions. A controlled comparison could hold the generator and versioned questions fixed, then report exact request matches and answer quality for each retrieval configuration.

\subsection{Open-ended answers and repeatability}\label{sec:6.3}

A two-choice grammar reduces the output to one of two labels. Open-ended answers require a reference-based rubric that can accept paraphrases and reject contradictions or missing required facts. The scorer and rubric should be fixed across policies, with a judge calibrated against human labels if automated scoring is used. Identical requests define reuse eligibility. Semantic agreement evaluates answer correctness. Temperature zero controls sampling, while GPU kernels, precision and batching can change floating-point results and possibly the selected token \cite{ref13}. An open-ended validation would repeat eligible requests without reuse and report both exact-output agreement and agreement in regression decisions. The fresh checks in this study cover the recorded CPU setup.

Some software questions recur across releases. Both HoH models answer the same 64 questions, and their outcomes are paired. Carried-forward references represent the latest observed answers when the record contains no intervening change. The later status is inferred from that history. The software replay and one-passage audit provide less direct evidence of repeatability than the fully uncached four-passage HoH experiment.

\section{Conclusion}\label{sec:7}

Exact request reuse reduced the number of generator calls needed to score each case in both retest panels. The conditions are concrete. The archived request must match the complete current request, the decoder must be repeatable, and the output must be scored with the current reference. The pandas regression illustrates why the last step matters. The HoH comparison illustrates why reuse coverage and answer quality should be measured together when retrieval depth changes.

\clearpage
\balance
\section*{Reproducibility}

The project source includes five experiment archives covering the software pilot, CPython replication, software reuse audit, HoH benchmark, and HoH context comparison. The archives record the corpus and checkpoint revisions, evaluation scripts, case identifiers, and predictions. The corpus source text can be retrieved from the pinned upstream releases. The trace verifier recomputes the principal counts, token totals, and paired estimates. Figures 1--5 and S1--S4 are assembled from the same archived Colab replay outputs. The software result is a trace replay with targeted fresh repeats. The four-passage HoH result uses uncached generation on both snapshots. VersionQA-Software and HoH-QAs are available through their respective dataset releases \cite{ref11,ref12}.

\bibliographystyle{unsrt}
\begingroup\raggedright
\bibliography{references}
\endgroup
\clearpage
\onecolumn
\setcounter{figure}{0}
\renewcommand{\thefigure}{S\arabic{figure}}
\renewcommand{\theHfigure}{supp.\arabic{figure}}

\section*{Supplementary results}

These figures provide release- and window-level results. The two-passage setting was evaluated for retrieval alone.

\begin{figure}[H]
\centering
\includegraphics[width=.90\textwidth]{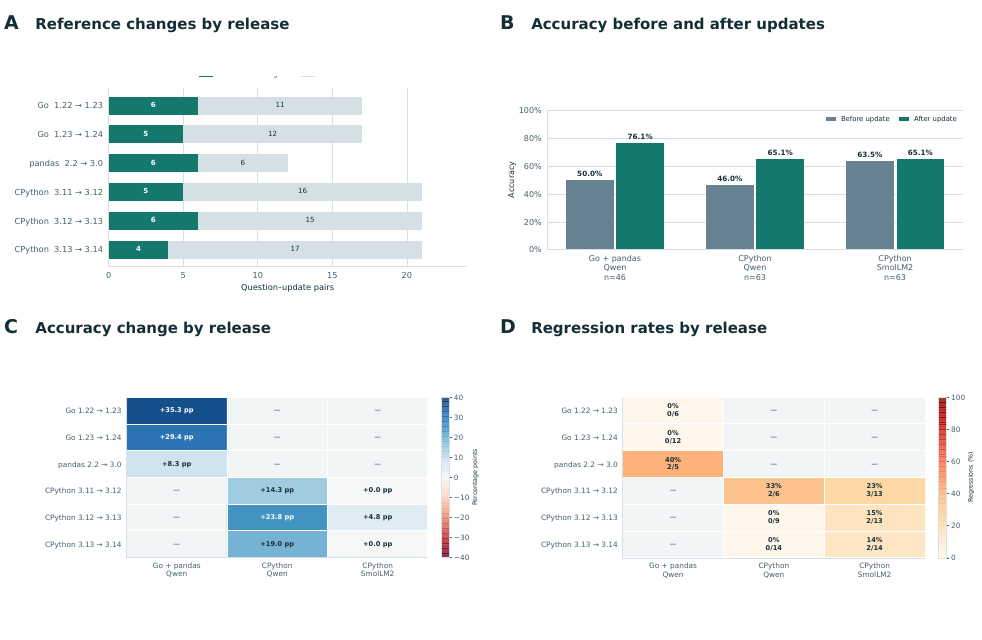}
\caption{Release-level software outcomes. A, counts of changed and stable references by release. B, model accuracy before and after each cohort's updates. C, paired release-level accuracy differences. D, regressions divided by initially correct cases.}\label{fig:S1}
\end{figure}

\begin{figure}[H]
\centering
\includegraphics[width=.90\textwidth]{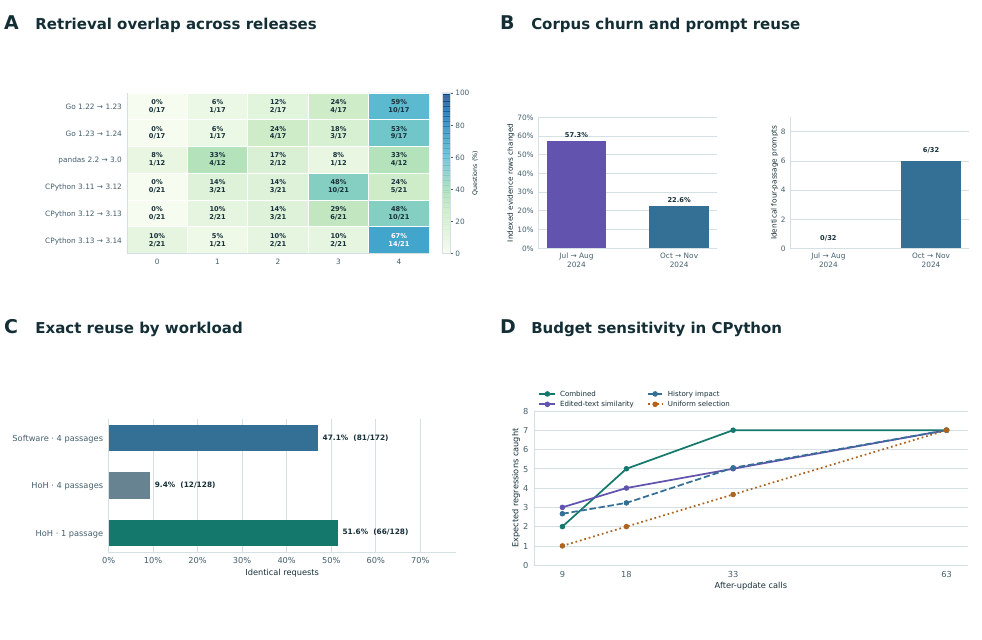}
\caption{Retrieval and ranking sensitivity. A, share of queries retaining each number of their four chunks. B, HoH corpus changes and prompt matching by window. C, exact-match rates across workloads. D, expected regression detection in the CPython/SmolLM2 cohort.}\label{fig:S2}
\end{figure}

\clearpage
\begin{figure}[H]
\centering
\includegraphics[width=.90\textwidth]{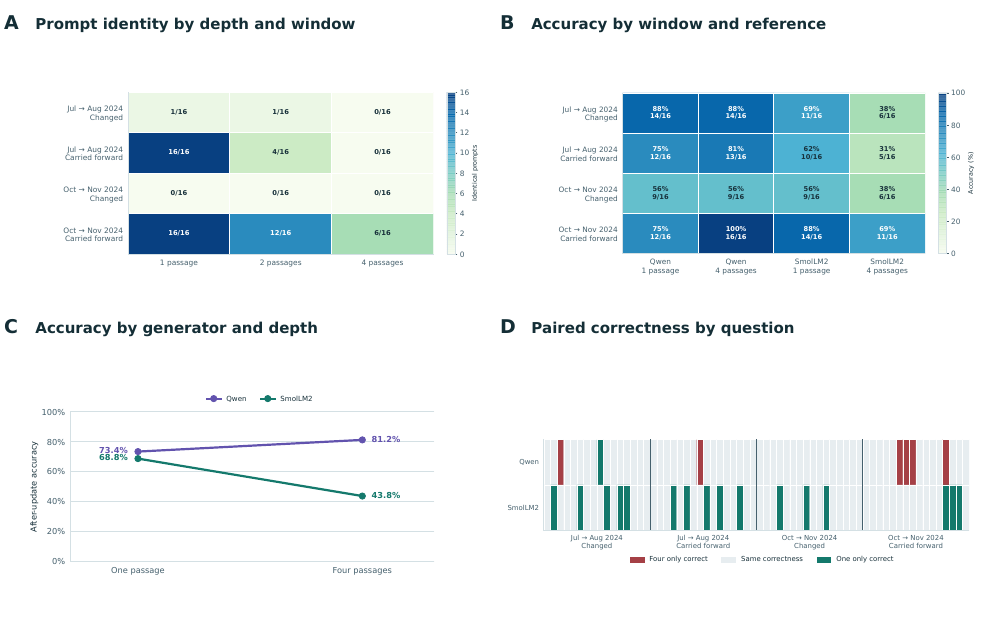}
\caption{Temporal context and answer quality. A, exact prompts by depth and update stratum. B, after-update accuracy by window, reference and model. C, accuracy with each passage depth. D, cases answered correctly only at one passage (teal), only at four passages (red), or with the same correctness (grey).}\label{fig:S3}
\end{figure}

\begin{figure}[H]
\centering
\includegraphics[width=.90\textwidth]{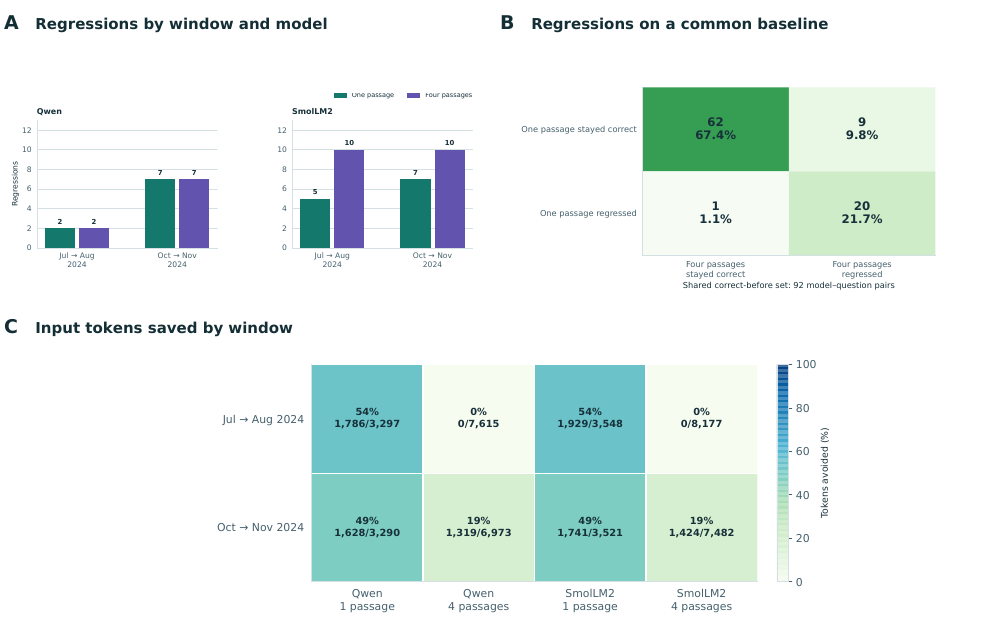}
\caption{Regression and token breakdowns. A, regression counts by window, model and retrieval depth. B, transitions among the 92 model--question pairs answered correctly at both depths before updating. C, projected input-token savings by window, model and depth.}\label{fig:S4}
\end{figure}
\end{document}